\pdfoutput=1
\documentclass[letterpaper]{article}
\usepackage[preprint]{aaai2027}
\usepackage[hyphens]{url}
\usepackage{graphicx}
\usepackage{natbib}
\usepackage{caption}
\IfFileExists{algorithm.sty}{\usepackage{algorithm}}{}
\IfFileExists{algorithmic.sty}{\usepackage{algorithmic}}{}
\IfFileExists{dblfloatfix.sty}{\usepackage{dblfloatfix}}{}

\usepackage{booktabs}
\usepackage{array}
\usepackage{amsmath}
\usepackage{amssymb}
\usepackage{amsfonts}
\usepackage{xspace}

\newcommand{\method}{\textsc{Cogent}\xspace}
\newcommand{\figplaceholder}[2]{%
  \fbox{\parbox[c][#1][c]{0.92\linewidth}{\centering\footnotesize\itshape #2}}%
}

\title{COGENT: Co-Evolving a Privileged Information Generator with Student Feedback for On-Policy Self-Distillation}

\author{
    Shaojie Shi\textsuperscript{\rm 1,2,*},
    Teqi Hao\textsuperscript{\rm 1,*},
    Bohao Lv\textsuperscript{\rm 1,2},
    Yuxuan Fu\textsuperscript{\rm 3},
    Rui Xu\textsuperscript{\rm 1,2},\\
    Zhengyu Shi\textsuperscript{\rm 1},
    Xihe Qiu\textsuperscript{\rm 3},
    Libo Wu\textsuperscript{\rm 1},
    Yinghui Xu\textsuperscript{\rm 1}
}
\affiliations{
    \textsuperscript{\rm 1}Fudan University \quad
    \textsuperscript{\rm 2}Shanghai Innovation Institute \quad
    \textsuperscript{\rm 3}Shanghai University of Engineering Science\\
    {\footnotesize \textsuperscript{*}Equal contribution.}
}

\begin{document}

\maketitle

\begin{abstract}
Privileged information (PI), such as hints or worked solutions, can improve a student model during training even though it is unavailable at inference time. On-policy self-distillation (OPSD) is a standard transfer mechanism, but prior methods fix the PI source in advance and cannot adapt as the student improves. We show that the most effective PI type depends on the reasoning domain and shifts as student capability grows, creating both domain mismatch and capability mismatch. We introduce \method, a closed-loop framework that co-evolves a dedicated PI generator alongside the student it teaches. \method cold-starts the generator via supervised fine-tuning on diverse PI types and refines it through reinforcement learning from verifiable student outcomes. Outcome-calibrated selection, a multiplicative leakage-robustness ladder, and reliability-gated outcome-conditioned credit convert noisy student rollouts into a reliable reward that favors transferable hints while filtering answer leakage. The refined generator then drives OPSD on student rollouts, and fresh feedback from the updated student initiates the next refinement round. Across nine mathematical, code, and financial reasoning benchmarks, \method achieves the highest solve rate on every dataset. Under matched student updates and distillation rollouts from the same base model, \method raises the equal-weighted average solve rate from $56.37\%$ to $63.82\%$, outperforming the strongest baseline by $+5.78$ points ($95\%$ CI $[+4.50, +7.00]$) with zero inference-time overhead. Gains are largest on difficult tasks, lifting \textsc{code\_contests} from $21.82\%$ to $35.00\%$. \method maintains strong accuracy under both answer-perturbation tests and structural or topical distribution shifts while preserving general capabilities across three external benchmarks.
\end{abstract}

\section{Introduction}

Large language models often solve hard reasoning problems when given training-time assistance---such as a hint, a high-level plan, or a worked solution---yet fail the same problems unaided. Such training-only guidance is \emph{privileged information} (PI) \citep{vapnik2009new,lopez2015unifying}. On-policy self-distillation (OPSD) converts PI into a lasting hint-free capability. A frozen \emph{teacher} reads the problem together with PI, while a trainable \emph{student}, initialized from the same base model, reads only the problem and matches the teacher on its own rollouts \citep{penaloza2026privileged,zhao2026self}. Because both roles share the same base architecture and initialization, OPSD isolates the behavior unlocked by PI and transfers it into the standalone student.

Existing OPSD methods treat the PI source as fixed. They rely on a ground-truth trace, an external model solution, or a single pre-generated hint held constant across domains and training steps \citep{penaloza2026privileged,liao2026self,zhang2026stephint}. This static design leaves substantial performance unrealized for two reasons. First, \emph{useful PI is domain dependent}: an algebraic identity helps in competition mathematics but rarely fixes an accounting-scope error in financial tables. Second, \emph{useful PI shifts with student capability}: elementary scaffolding helps a weak model but becomes redundant once the student improves and needs guidance only at harder decision points. While recent work highlights student-specific rationale suitability in offline distillation \citep{yang2026trajectories}, static PI sources remain mismatched to both domain and evolving student state during online OPSD.

We resolve this mismatch by making PI generation a coupled learning problem that evolves alongside the student. Our framework, \method, trains a dedicated PI generator in three stages. First, supervised cold-start fine-tuning teaches the generator to produce a diverse pool of PI types. Second, reinforcement learning from verifiable student feedback refines the generator to produce hints that lift the current student's solve rate. Third, OPSD distills the resulting privileged teacher into the student on its own rollouts. Alternating Stages~2 and~3 keeps the generator aligned with both the task domain and the improving student.

Turning verifiable student rollouts into a usable generator reward presents two statistical challenges. Estimating hint utility from a small number of stochastic rollouts induces a severe winner's curse, where the top empirical hint is often merely lucky. Meanwhile, a hint can inflate its apparent help by leaking the answer rather than teaching a transferable method. \method addresses both issues through three mechanisms: (1) outcome-calibrated selection to suppress small-sample selection bias; (2) a multiplicative leakage-robustness ladder combining a hard zero veto on direct answer leakage with soft shortcut and reliance dampers plus sibling-transfer checks; and (3) outcome-conditioned credit applied only at the granularity supported by measured split-half reliability.

We evaluate \method across mathematical, code, and financial reasoning benchmarks, covering in-distribution solve rates, answer-perturbation robustness, structural and topical distribution shifts, and general-capability retention. Our main contributions are:
\begin{itemize}
\item We empirically characterize domain and capability mismatch in privileged-information self-distillation, showing that optimal PI types reverse across domains and shift as the student improves.
\item We propose \method, a closed-loop co-evolution framework that couples a learnable PI generator to the evolving student via outcome-calibrated selection, a multiplicative leakage-robustness ladder, and reliability-gated credit assignment.
\item We validate \method across nine primary benchmarks, four structural/topical OOD shifts, and four model families (0.6B--8B), achieving the top solve rate on every primary dataset ($56.37\% \to 63.82\%$ unweighted average) with zero inference-time overhead.
\end{itemize}

\section{Related Work}

\paragraph{Privileged information and on-policy self-distillation.}
Learning using privileged information exploits training-only side information \citep{vapnik2009new} and connects directly to teacher--student knowledge distillation \citep{lopez2015unifying,hinton2015distilling}. For reasoning LLMs, privileged-information distillation supervises an unconditioned student with a hint- or solution-conditioned teacher \citep{penaloza2026privileged}. On-policy distillation queries the teacher on the student's own rollouts to remove exposure mismatch \citep{agarwal2024policy}, and on-policy self-distillation (OPSD) instantiates teacher and student from one base model under two prompts \citep{zhao2026self}. Recent OPSD variants explore hybrid trajectories, multi-agent self-play, evidence-guided masking, and contrastive teacher views \citep{ding2026hdpo,zhang2026pi,lazaridis2026edgeopd,pan2026rlcsdreinforcementlearningcontrastive}. Complementary analyses examine how much OPSD gains stem from problem-specific privileged information versus context-induced teacher behavior \citep{ichihara2026privileged,shrestha2026rethinking}, and \citet{zhang2026latent} compress retrieved trajectories into continuous latent teacher tokens. Unlike fixed-context OPSD and latent conditioning, \method\ trains an explicit natural-language PI generator coupled to the evolving student and audits its hints for leakage and cross-perturbation transfer.

\paragraph{Learning to hint and credit assignment.}
Several works train models to generate hints or select student-aligned rationales. \citet{yang2026trajectories} characterize student-specific trajectory suitability for offline distillation, while \citet{xia2026learning} optimize a hinter with a transfer-weighted RL reward. Self-hinting, stepwise hints, and curriculum guidance further reshape RL rollouts under verifiable rewards \citep{liao2026self,zhang2026stephint,hossain2026hintmr,nath2025adaptive,yu2026knowrlboostingllmreasoning}. Concurrent work \citep{jiang2026evohint} also alternates between an evolving agent and a reflective hint generator under outcome rewards and self-distillation. \method\ differs along three axes: (1) cold-starting on a diverse multi-type PI pool enables per-problem cross-domain adaptation across math, finance, and code; (2) our Stage-2 reward explicitly counters small-sample winner's curse via split-sample Beta shrinkage and filters answer leakage through a multiplicative ladder; and (3) we couple generator learning with reliability-gated credit assignment. Prior credit-reweighting methods design fixed token- or step-level weights \citep{wei2026amr,xie2025capo,shen2026generic,heakl2026cepo,ding2026keep,xie2026positionbiasonpolicydistillation}; \method\ instead introduces a data-driven split-half reliability test to select credit granularity automatically.

\section{Method}

\begin{figure*}[t]
\centering
\IfFileExists{cogent-workflow.pdf}{%
  \includegraphics[width=0.82\textwidth]{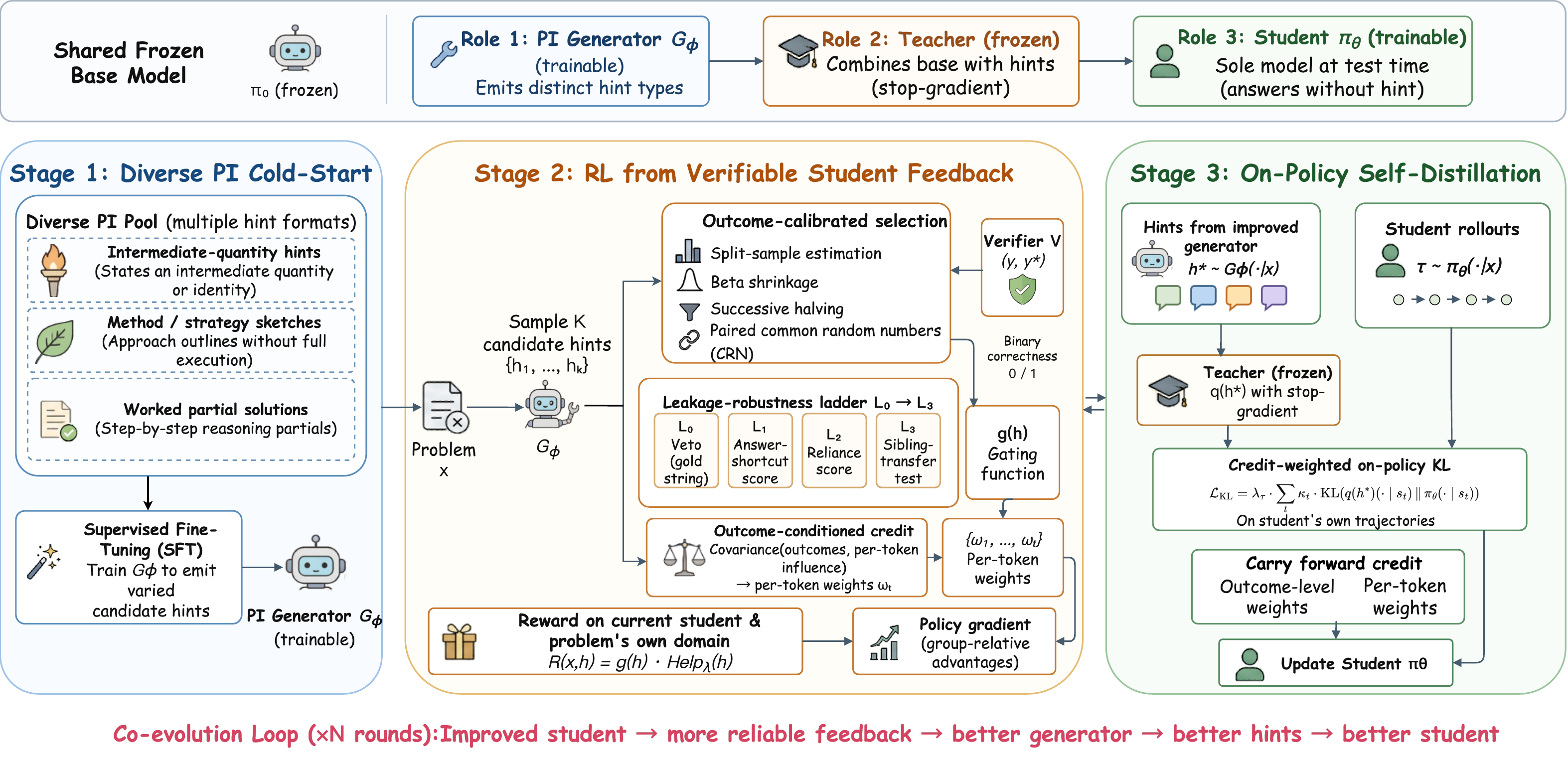}%
}{%
  \figplaceholder{8.6cm}{Placeholder for the \method\ method overview.}%
}
\caption{Overview of \method. One base model $\pi_0$ initializes three roles: a trainable PI generator $G_\phi$, a frozen teacher $q_h$ conditioned on problem plus hint, and a trainable student $\pi_\theta$ (the sole model deployed at test time). Stage~1 cold-starts $G_\phi$ on diverse PI types. Stage~2 refines $G_\phi$ via RL from verifiable student feedback (outcome-calibrated selection, leakage gate $g(h)$, and outcome-conditioned credit). Stage~3 distills $q_{h^\star}$ into $\pi_\theta$ on student rollouts. Stages~2 and~3 alternate so that the improving student continually reshapes the generator's reward landscape.}
\label{fig:overview}
\end{figure*}

\subsection{Problem Setup and Notation}

We are given a base language model $\pi_0$ and reasoning problems $x$, each paired with a verifiable gold answer $y^\star$ and a programmatic verifier $V(y,y^\star)\in\{0,1\}$. Three roles are initialized from $\pi_0$, differing in their inputs and trainability. The \emph{student} $\pi_\theta$ reads only $x$ and is the sole model used at inference time. The \emph{privileged-information generator} $G_\phi$ reads $x$ together with student context $c$---a failed student rollout $\tau^-$ when $\pi_\theta$ currently fails $x$, or empty otherwise---and emits privileged information $h\sim G_\phi(\cdot\mid x,c)$ (such as a formula hint, strategy sketch, worked partial solution, or posterior error diagnosis). We leave $c$ implicit and write $G_\phi(\cdot\mid x)$ below. The \emph{teacher} remains frozen at $\pi_0$ and reads $(x,h)$, inducing
\begin{equation}
\begin{aligned}
q_h(a\mid s_t) &\;=\; \pi_0\!\left(a \mid x, h, s_{<t}\right), \\
\pi_0(a\mid s_t) &\;=\; \pi_0\!\left(a \mid x, s_{<t}\right),
\end{aligned}
\end{equation}
where $s_t=(x,s_{<t})$ is the state after prefix $s_{<t}$. Because $q_h$ and $\pi_0$ are the \emph{same frozen model} under two contexts, their difference isolates the effect of $h$ rather than model capacity. Our atomic influence signal is the per-token log-density ratio
\begin{equation}
\Delta_h(s_t,a) \;=\; \log q_h(a\mid s_t) - \log \pi_0(a\mid s_t),
\label{eq:delta}
\end{equation}
which measures how strongly hint $h$ increases the frozen model's log-probability for token $a$ at state $s_t$.

For a policy $\pi$ and hint $h$, let $p_\pi(h)=\mathbb{E}_{\tau\sim\pi(\cdot\mid x,h)}\,V(\mathrm{ans}(\tau),y^\star)$ denote the hinted solve rate and $p_\pi(\varnothing)$ the unaided solve rate. A hint's immediate help to the current student is $\mathrm{Help}(h)=p_{\pi_\theta}(h)-p_{\pi_\theta}(\varnothing)$. Standard on-policy self-distillation (OPSD) trains $\pi_\theta$ on its own hint-free rollouts by minimizing forward KL divergence against a stop-gradient teacher:
\begin{equation}
\mathcal{L}_{\mathrm{OPSD}}(\theta)
= \mathbb{E}_{x}\,\mathbb{E}_{\tau\sim\pi_\theta(\cdot\mid x)}
\sum_{t} \mathrm{KL}\!\left(q_h(\cdot\mid s_t)\,\big\|\,\pi_\theta(\cdot\mid s_t)\right).
\label{eq:opsd}
\end{equation}
Rather than fixing $h$ before training, \method\ learns $G_\phi$ and alternates generator refinement with student distillation (Figure~\ref{fig:overview}; Algorithm~\ref{alg:cogent}).

\subsection{Stage 1: Diverse Privileged-Information Cold-Start}

A generator restricted to one hint format cannot adapt across domains, and running RL from a base model that has never produced structured PI yields almost no reward variance. We assemble a supervised pool $\mathcal{D}_{\mathrm{PI}}$ spanning six PI types---free explanations, chain-of-thought sketches, domain knowledge, structured solutions, high-level plans, and posterior failure feedback---keeping only instances that pass the verifier and contain no gold answer. Stage~1 initializes $G_\phi$ via supervised fine-tuning:
\begin{equation}
\mathcal{L}_{\mathrm{cold}}(\phi) = -\,\mathbb{E}_{(x,h)\sim\mathcal{D}_{\mathrm{PI}}} \log G_\phi(h\mid x).
\end{equation}

\subsection{Stage 2: Reinforcement Learning from Verifiable Student Feedback}

Evaluating hints with a small number of student rollouts introduces two failure modes: variance-driven selection bias and answer leakage. \method\ stabilizes student feedback through three components before updating $G_\phi$.

\paragraph{Outcome-calibrated selection.}
Selecting the candidate with the highest raw empirical help suffers from the winner's curse: the apparent winner is often merely lucky and fails to hold up on fresh rollouts. We counter this with three safeguards. First, a \emph{split-sample} design estimates each hint's calibration solve rate $\hat p(h)$ on rollouts disjoint from those used in distillation, eliminating self-inclusion bias. Second, a Jeffreys Beta posterior shrinks raw counts, $\hat p(h)=(c_h+\tfrac12)/(n_h+1)$, pulling low-sample candidates toward the prior. Third, \emph{successive halving} \citep{jamieson2016nonstochastic} allocates a coarse rollout budget to all candidates, focuses remaining rollouts on top survivors, and re-estimates the winner on fresh draws.

\paragraph{Leakage-robustness ladder.}
A hint can increase hinted accuracy either by teaching a transferable method or by exposing the answer. We score each candidate against the frozen base model $\pi_0$ along four rungs of increasing cost. $L_0$ is a hard veto that rejects any hint containing the normalized gold answer string or value. $L_1$ measures direct answer-shortcutting under a reasoning-free direct-answer template $\mathrm{DA}$:
\begin{equation}
\begin{aligned}
L_1(h) = \tfrac{1}{|y^\star|}\big[ &\log \pi_0(y^\star\mid x,h,\mathrm{DA}) \\
&- \log \pi_0(y^\star\mid x,\mathrm{DA})\big].
\end{aligned}
\end{equation}
$L_2$ measures trajectory reliance on the hint:
\begin{equation}
\begin{aligned}
L_2(h,\tau) &= \tfrac{1}{|\tau|}\big[\log \pi_0(\tau\mid x,h) - \log \pi_0(\tau\mid x)\big] \\
&= \tfrac{1}{|\tau|}\textstyle\sum_t \Delta_h(s_t,\tau_t).
\end{aligned}
\end{equation}
$L_3$ measures sibling transfer on answer-perturbed training siblings $x'$ that preserve the solution method while changing numeric values: $L_3(h)=\big[\mathrm{Help}_{x'}(h)/\mathrm{Help}_{x}(h)\big]_0^1$ (defined as $1$ when $\mathrm{Help}_{x}(h)\le 0$, or when no verified sibling operator applies, as in code). Because $L_0$--$L_2$ require only string checks and frozen log-probabilities, they cover every candidate; $L_3$ additionally covers math and finance training items.

The rungs combine into a multiplicative gate:
\begin{equation}
\begin{aligned}
g(h) &= \mathbf{1}\big[L_0\ \text{accepts}\big]\cdot L_3(h)\cdot \gamma_1(h)\,\gamma_2(h), \\
\gamma_j(h) &= e^{-\lambda_j\,\mathrm{relu}(L_j(h))} \in (0,1],
\end{aligned}
\label{eq:gate}
\end{equation}
with $L_2$ averaged over calibration rollouts $\mathcal{T}_h$ and decay rates $\lambda_1{=}1.0,\lambda_2{=}0.35$ fixed in Appendix~C. Here $L_0$ and $L_3{=}0$ enforce exact zero gates, whereas $\gamma_1$ and $\gamma_2$ act as soft shortcut and reliance dampers rather than standalone proofs of leakage (since helpful transferable hints can also elevate $L_2$). Unlike an additive penalty that raw help can offset linearly, multiplicative gating zeros out $L_0$-vetoed or non-transferring hints and scales down shortcut-heavy gains. Any hint vetoed by $L_0$ is excluded from selection but retained in the RL advantage group with nonpositive reward so that Eq.~\eqref{eq:pg} actively pushes $G_\phi$ away from leaking.

\paragraph{Outcome-conditioned credit.}
Given an ensemble of $K$ candidate hints $h_1,\dots,h_K$ with calibrated solve rates $\hat p_1,\dots,\hat p_K$, we identify which positions in a verified trajectory $\tau$ carry transferable reasoning. At each token position $t$ with state $s_t$ and token $a_t$, we compute the within-problem covariance between hint outcomes and hint influence:
\begin{equation}
\begin{aligned}
c_t &= \tfrac{1}{K}\sum_{i=1}^{K} \big(\hat p_i - \bar p\big)\big(\Delta_{h_i}(s_t,a_t) - \bar\Delta_t\big), \\
\omega_t &= \begin{cases} r_t/\bar r, & \bar r > 0, \\ 1, & \bar r = 0, \end{cases}
\end{aligned}
\label{eq:oca}
\end{equation}
where $\bar p$ and $\bar\Delta_t$ are ensemble means, $r_t=\mathrm{relu}(c_t)$, and $\bar r=\mathrm{mean}_{t'} r_{t'}$. Tokens receive higher weight when hints that boost accuracy also raise the frozen model's confidence at that token. When $c_t$ carries no positive signal (including $K{=}1$), $\omega_t$ defaults to $1$ and recovers unweighted OPSD.

Because each $c_t$ is estimated from $K$ hints, noisy ensembles can degrade fine-grained weights. We therefore construct candidate weights at three granularities: per-token weights $\omega_t$, contiguous step weights (mean of $\omega_t$ over 20-token steps), and trajectory weights $\lambda_\tau$ (proportional to the mean of $\mathrm{relu}(c_t)$ over $\tau$, normalized to unit mean across a problem's rollouts). For each granularity, we measure split-half reliability as the Spearman correlation between weights fitted on two disjoint halves of a problem's calibration rollouts. \method\ automatically selects the finest granularity clearing a preregistered threshold $r_{\min}{=}1/3$ (corresponding to full-data Spearman--Brown reliability $0.50$), falling back to uniform weights when none passes.

\paragraph{Generator objective.}
Combining calibration, leakage gating, and trajectory credit defines the generator reward:
\begin{equation}
R(x,h) = g(h)\,\mathrm{relu}\big(\widehat{\mathrm{Help}}_\lambda(h)\big) + \min\big(\widehat{\mathrm{Help}}_\lambda(h),0\big),
\label{eq:reward}
\end{equation}
where the gate attenuates only nonnegative gains while preserving the full penalty on harmful hints. The credit-weighted help objective is
\begin{equation}
\widehat{\mathrm{Help}}_\lambda(h) = \frac{\sum_{\tau\in\mathcal{T}_h}\lambda_\tau V(\tau)+\tfrac12}{n_h+1} \;-\; \hat p(\varnothing),
\label{eq:helplambda}
\end{equation}
evaluated over the $n_h$ calibration rollouts $\mathcal{T}_h$ with $\sum_{\tau\in\mathcal{T}_h}\lambda_\tau=n_h$. Note that Eq.~\eqref{eq:helplambda} is a credit-weighted optimization objective rather than an ordinary solve probability: failed trajectories ($V(\tau){=}0$) contribute zero to the numerator while remaining in $n_h$, and setting $\lambda_\tau\equiv 1$ recovers plain Beta-shrunk help. Both $\widehat{\mathrm{Help}}_\lambda$ and $L_3$ serve strictly as Stage-2 generator rewards, whereas all final evaluations test the unaided student without hints. We optimize $G_\phi$ with group-relative policy gradients \citep{shao2024deepseekmath}:
\begin{equation}
\max_{\phi}\; \mathbb{E}_{x}\,\mathbb{E}_{h\sim G_\phi(\cdot\mid x)}\, R(x,h).
\label{eq:pg}
\end{equation}

\subsection{Stage 3: Self-Distillation and Co-Evolution}

Given the refined generator $G_\phi$, Stage~3 samples a hint $h^\star\sim G_\phi(\cdot\mid x)$ for each training problem, forms the frozen teacher $q_{h^\star}$, and updates $\pi_\theta$ on its own hint-free rollouts:
\begin{equation}
\begin{aligned}
\mathcal{L}_{\mathrm{distill}}(\theta)
&= \mathbb{E}_{x}\,\mathbb{E}_{\tau\sim\pi_\theta(\cdot\mid x)} \\
&\quad \lambda_\tau \sum_{t} \kappa_t \,\mathrm{KL}\!\left(q_{h^\star}(\cdot\mid s_t)\,\big\|\,\pi_\theta(\cdot\mid s_t)\right),
\end{aligned}
\label{eq:distill}
\end{equation}
with stop-gradient on $q_{h^\star}$. Here $\kappa_t$ applies the Stage-2 reliability-selected granularity: $\kappa_t{=}\omega_t$ at token level, the step mean of $\omega_t$ at step level, or $\kappa_t{=}1$ at trajectory/uniform level. The calibrated outcomes $\hat p_1,\dots,\hat p_K$ from the problem's $K$-hint ensemble remain fixed during Stage~3, while $\Delta_{h_i}(s_t,a_t)$ is evaluated by teacher forcing with frozen $\pi_0$ on each student rollout ($K{+}1$ frozen forward passes per rollout). After updating $\pi_\theta$, the loop returns to Stage~2 so $G_\phi$ re-optimizes against fresh feedback from the stronger student. We run two co-evolution rounds (generator first, student second), partitioning the matched student-update budget across rounds.

\begin{algorithm}[tb]
\caption{One Co-Evolution Round of \method}
\label{alg:cogent}
\begin{algorithmic}[1]
\REQUIRE Frozen base teacher $\pi_0$, current student $\pi_\theta$, generator $G_\phi$, training problems $\mathcal{X}$, ensemble size $K$.
\STATE \textbf{Stage 2 (Generator Refinement):}
\FOR{each problem $x \in \mathcal{X}$}
  \STATE Sample $K$ candidate hints $\{h_i\}_{i=1}^K \sim G_\phi(\cdot\mid x,c)$ using failed attempt $c=\tau^-$ if $\pi_\theta$ fails $x$.
  \STATE Run split-sample calibration rollouts under $\pi_\theta$ (with $h_i$ and $\varnothing$ under common random numbers) via successive halving to obtain Beta-shrunk $\hat p_i$ and $\hat p(\varnothing)$.
  \STATE Compute ladder scores $L_0$--$L_3$ and multiplicative gate $g(h_i)$ (Eq.~\ref{eq:gate}); exclude $L_0$-vetoed hints from selection while retaining them in the RL group.
  \STATE Compute outcome-conditioned credit (Eq.~\ref{eq:oca}) and select finest granularity clearing split-half $r_{\min}{=}1/3$.
  \STATE Form credit-weighted rewards $R(x,h_i)$ (Eqs.~\ref{eq:reward}--\ref{eq:helplambda}).
\ENDFOR
\STATE Update $G_\phi$ via group-relative policy gradient (Eq.~\ref{eq:pg}).
\STATE \textbf{Stage 3 (On-Policy Self-Distillation):}
\STATE Draw fresh hint $h^\star \sim G_\phi(\cdot\mid x)$ and student rollouts $\tau \sim \pi_\theta(\cdot\mid x)$; evaluate $\Delta_{h_i}$ under frozen $\pi_0$ to form $(\lambda_\tau, \kappa_t)$ and update $\pi_\theta$ via Eq.~\eqref{eq:distill}.
\RETURN Updated $(G_\phi, \pi_\theta)$.
\end{algorithmic}
\end{algorithm}

\section{Experiments}

\subsection{Setup}

\paragraph{Models and compute protocol.}
Unless stated otherwise, all three roles are initialized from Qwen3-4B-Instruct \citep{yang2025qwen3} (the \emph{Base} row in every table): the teacher remains frozen under a hint prompt, while the student and generator train separately from the same starting weights. The motivation study uses Qwen3-30B-A3B, and Appendix~A sweeps 0.6B--8B across Qwen, Llama, and Phi. Within each main comparison, every method trains on the same problems from the same initialization with matched student updates ($400$ steps) and student-stage distillation rollouts ($36\text{K}$). \method\ incurs additional training-time rollouts for candidate generation, calibration, and generator updates (detailed in Appendix~C), while inference deploys only the standalone greedy-decoded student with zero extra latency and no inference-time hyperparameter sweep.

\paragraph{Benchmarks and evaluation protocol.}
The held-in suite spans seven benchmarks across three reasoning domains: \textsc{math500} \citep{hendrycks2021measuring,lightman2023lets}, \textsc{aime24}, \textsc{aime25}, \textsc{finqa} \citep{chen2021finqa}, \textsc{docfinqa} \citep{reddy2024docfinqa}, \textsc{code\_contests} \citep{li2022competition}, and \textsc{livecodebench} \citep{jain2025livecodebench} (3,849 problems total). We also evaluate \emph{answer-perturbation robustness} on perturbed \textsc{math500} and \textsc{finqa} (450 problems; Appendix~C), which preserve solution structure while changing numeric values. Because these suites share perturbation operators with training rung $L_3$, we additionally evaluate broader \emph{structural and topical OOD generalization} on four distinct shifts in Appendix~B (\textsc{math-statement-reorder}, \textsc{finqa-table-reformat}, \textsc{math-applied-domain}, and \textsc{finqa-cross-industry}). The metric is hint-free \emph{solve rate} under greedy decoding (16,384-token cap), averaged over three seeds (42, 43, 44). All training items are excluded from evaluation splits. We quantify problem-sampling uncertainty via 95\% paired bootstrap confidence intervals clustered at the problem level (noting that three training seeds do not support seed-level significance tests). A verifier equivalence check allowing fraction/decimal equivalence (e.g., $41/80 = 0.5125$) and retraining with the updated verifier slightly shifts absolute scores without changing method rankings or \method's margin (Appendix~B).

\subsection{Privileged Information is Domain and Student Dependent}

\begin{table}[tb]
\centering
\footnotesize
\setlength{\tabcolsep}{3pt}
\caption{Motivation study: flip rate for Qwen3-30B-A3B, defined as the fraction of $n$ initially failed problems solved after injecting each PI type (knw.\ knowledge, sol.\ solution, fb.\ feedback; datasets abbreviated as in Table~\ref{tab:main}). All injected PI is screened by GPT-5.5 to exclude gold answers; best per row in \textbf{bold}. Mathematics counts are small because the 30B model already solves most items unaided.}
\label{tab:flip}
\begin{tabular}{@{}lcccccc@{}}
\toprule
Dataset ($n$) & free & cot & knw. & sol. & plan & fb. \\
\midrule
\textsc{m500} (9) & 0.67 & 0.78 & \textbf{0.89} & 0.78 & 0.56 & 0.67 \\
\textsc{a24} (4) & 0.75 & \textbf{1.00} & \textbf{1.00} & 0.25 & 0.75 & 0.75 \\
\textsc{a25} (6) & 0.17 & 0.33 & 0.67 & 0.50 & \textbf{0.83} & 0.50 \\
\midrule
\textsc{fqa} (324) & 0.50 & 0.42 & 0.39 & 0.41 & 0.44 & \textbf{0.73} \\
\midrule
\textsc{cc} (86) & 0.26 & \textbf{0.27} & 0.19 & \textbf{0.27} & 0.24 & 0.12 \\
\textsc{lcb} (215) & 0.29 & \textbf{0.31} & 0.25 & 0.27 & 0.29 & 0.14 \\
\bottomrule
\end{tabular}
\end{table}

\begin{table*}[t]
\centering
\footnotesize
\renewcommand{\arraystretch}{0.92}
\setlength{\tabcolsep}{3pt}
\caption{Main results: per-dataset hint-free solve rate (accuracy \%), greedy decoding, three seeds, matched student updates ($400$) and student-stage rollouts ($36\text{K}$). Held-in: \textsc{math500} (M500), \textsc{aime24} (A24), \textsc{aime25} (A25), \textsc{finqa} (FQA), \textsc{docfinqa} (DFQA), \textsc{code\_contests} (CC), \textsc{livecodebench} (LCB). Pert.: answer-perturbed \textsc{math500} / \textsc{finqa} (pM500 / pFQA). Avg: unweighted (eq.) and problem-count-weighted (wt.) means across all nine sets. Key paired problem-clustered 95\% CIs: \method$-$Fixed-PI-OPSD $= +5.78\;[+4.50,+7.00]$ (eq.), $+7.12\;[+5.50,+8.50]$ (wt.), A24 $+4.44\;[+1.50,+7.50]$, A25 $+6.67\;[+2.50,+10.50]$; \method$-$STaR-SFT $= +5.83\;[+4.30,+7.40]$ (wt.). Best in \textbf{bold}.}
\label{tab:main}
\begin{tabular}{l ccccccc cc cc}
\toprule
 & \multicolumn{7}{c}{Held-in} & \multicolumn{2}{c}{Pert.} & \multicolumn{2}{c}{Avg} \\
\cmidrule(lr){2-8}\cmidrule(lr){9-10}\cmidrule(lr){11-12}
Method & M500 & A24 & A25 & FQA & DFQA & CC & LCB & pM500 & pFQA & eq. & wt. \\
\midrule
Base & 93.60 & 60.00 & 50.00 & 70.36 & 18.00 & 21.82 & 53.18 & 71.33 & 69.00 & 56.37 & 55.48 \\
\midrule
STaR-SFT~\citep{zelikman2022star} & 94.33 & 64.44 & 47.78 & 72.86 & 18.94 & 21.41 & 54.91 & 73.78 & 70.78 & 57.69 & 57.07 \\
RFT~\citep{yuan2023scaling} & 94.67 & 57.78 & 48.89 & 71.11 & 17.75 & 23.23 & 54.66 & 72.44 & 69.56 & 56.68 & 56.22 \\
Vanilla RLVR~\citep{shao2024deepseekmath} & 94.00 & 66.67 & 50.00 & 69.83 & 17.79 & 24.85 & 53.84 & 72.00 & 71.33 & 57.81 & 55.85 \\
HiLL~\citep{xia2026learning} & 95.27 & 62.22 & 43.33 & 70.04 & 18.00 & 26.26 & 53.14 & 72.44 & 70.22 & 56.77 & 55.84 \\
Fixed-PI-OPSD~\citep{penaloza2026privileged} & 93.40 & 66.67 & 53.33 & 71.58 & 18.15 & 25.05 & 51.50 & 70.67 & 72.00 & 58.04 & 55.78 \\
Diverse-PI-OPSD & 94.00 & 53.33 & 43.33 & 71.75 & 18.44 & 29.09 & 55.26 & 71.33 & 72.00 & 56.50 & 56.90 \\
RLCSD~\citep{pan2026rlcsdreinforcementlearningcontrastive} & 93.60 & 58.89 & 45.56 & 70.04 & 17.72 & 27.47 & 53.52 & 72.44 & 70.44 & 56.63 & 55.73 \\
SDPO~\citep{hubotter2026sdpo} & 86.93 & 28.89 & 21.11 & 71.49 & 16.96 & 11.11 & 41.83 & 65.11 & 70.44 & 45.99 & 51.05 \\
IW-OPD~\citep{xie2026positionbiasonpolicydistillation} & 94.80 & 66.67 & 50.00 & 71.75 & 17.90 & 24.85 & 52.80 & 72.00 & 68.00 & 57.64 & 55.99 \\
\midrule
\textbf{\method (ours)} & \textbf{97.30} & \textbf{71.11} & \textbf{60.00} & \textbf{76.00} & \textbf{22.00} & \textbf{35.00} & \textbf{60.00} & \textbf{76.00} & \textbf{77.00} & \textbf{63.82} & \textbf{62.90} \\
\bottomrule
\end{tabular}
\end{table*}

\paragraph{Privileged-information types.}
We evaluate six PI forms spanning prior literature: \emph{free} explanations conditioned on gold \citep{yuan2026vision,penaloza2026privileged}, teacher \emph{cot} \citep{zhao2026self,zelikman2022star}, \emph{knowledge} (theorems or algorithms) \citep{liao2026self,yu2026knowrlboostingllmreasoning}, structured \emph{solution} sketches \citep{penaloza2026privileged}, value-free \emph{plan} outlines \citep{zhang2026stephint,xia2026learning}, and posterior \emph{feedback} diagnosing $\tau^-$ \citep{wei2026amr}. Every instance across all methods is screened by GPT-5.5 to remove gold answers.

\paragraph{Domain and student dependence.}
Table~\ref{tab:flip} shows that no single PI type dominates across domains. On \textsc{finqa} ($n{=}324$), posterior feedback reaches a $0.73$ flip rate versus at most $0.50$ for prior hints. On code ($n{=}86, 215$), posterior feedback flips to the \emph{weakest} type ($0.12, 0.14$), while teacher CoT and solution sketches lead. Mathematics again favors knowledge and plans.

Tracking Qwen3-4B before and after training confirms that optimal PI also shifts with capability: once financial accuracy rises, previously helpful financial hint types collapse or turn harmful while code hints gain strength. An explicit-answer control becomes actively harmful once the student must transfer the skill without hints, motivating our leakage gate. Furthermore, the potential gain from per-problem adaptation (the \emph{headroom}) is large: an oracle picking the best PI type per problem raises held-out help by $+12.8$ points, compared with $+1.7$ for random selection and $+0.64$ for a single fixed prompt. Almost all achievable gain resides in per-problem adaptation.

\subsection{Main Results}

Table~\ref{tab:main} compares \method\ against nine baselines initialized from the same base model. \method\ attains the highest solve rate on all nine benchmarks, lifting the equal-weighted average from $56.37\%$ to $63.82\%$ and outperforming the strongest baseline (Fixed-PI-OPSD) by $+5.78$ points (95\% CI $[+4.50, +7.00]$) unweighted and $+7.12$ ($[+5.50, +8.50]$) problem-weighted ($+5.83\;[+4.30, +7.40]$ over STaR-SFT). Gains are largest on challenging tasks---raising \textsc{code\_contests} from $21.82\%$ to $35.00\%$ and \textsc{aime25} from $50.00\%$ to $60.00\%$---while still pushing \textsc{math500} from $93.60\%$ to $97.30\%$. Although absolute accuracy on long-context \textsc{docfinqa} ($22.00\%$) and \textsc{code\_contests} ($35.00\%$) leaves substantial room for future progress, \method\ delivers consistent cross-domain improvements. For SDPO, validation-only LR/KL tuning raises its average from $45.99\%$ to $50.50\%$ (Appendix~B), showing hyperparameter sensitivity while leaving it well below Base ($56.37\%$).

\paragraph{Perturbation, OOD, and cross-family generalization.}
On answer-perturbed suites (pM500 / pFQA), \method\ reaches $76.00\%$ and $77.00\%$, showing that learned reasoning survives numeric changes. On the four genuinely distinct structural and topical OOD suites in Appendix~B, \method\ exceeds Fixed-PI-OPSD by $+4.6$ to $+5.8$ points across all four shifts (e.g., $62.30\%$ vs.\ $56.50\%$ on \textsc{math-statement-reorder} and $60.50\%$ vs.\ $55.20\%$ on \textsc{finqa-table-reformat}). Across model scales and families (Appendix~A, single-seed compact suite), full \method\ improves Qwen3-0.6B, Qwen3-8B, Llama-3B, and Phi-4-mini by $+5.8$, $+7.2$, $+6.5$, and $+7.0$ points over their respective base anchors.

\subsection{Generator Co-Evolution Improves Privileged Information}

Refining $G_\phi$ with verifiable student feedback directly improves hint quality. Relative to the cold-started generator, feedback-refined $G_\phi$ raises delivered hint help by $+3.16$ points ($[+0.15, +6.13]$) and reaches $+2.42$ net help overall, led by finance ($+6.37$) and code ($+3.63$). On the compact suite with the generator held cold-started, per-problem calibrated selection and distillation already lifts perturbation accuracy by $+2.17$ ($[+0.87, +3.46]$) over three seeds versus $+0.58$ for uniform distillation.

\subsection{Ablations}

\paragraph{Co-evolution.}
Table~\ref{tab:coevo} strips the loop one stage at a time across the nine-dataset suite. Each stage contributes: cold-start selection beats fixed PI, one refinement round roughly doubles the student gain ($+3.50$ held-in / $+3.20$ pert.), and closing the loop doubles it again to $+7.78 / +6.34$ as mean hint help climbs from $0.35$ to $0.52$. Conversely, alternating with raw uncalibrated help lifts post-hoc leakage to $\sim 1.1\%$ and turns perturbation accuracy negative ($-0.30$). Co-evolution amplifies whichever reward drives it, making Stage-2 calibration and gating essential for stability. To isolate student adaptation from extra generator budget, Appendix~B reports an independent budget-matched control (\emph{Frozen-feedback-student}) that matches generator rounds ($2$), $K{=}8$, feedback rollouts ($128$), and student updates ($400$): adapting feedback to the evolving student raises gains from $+4.23 / +3.10$ to $+6.10 / +5.00$.

\begin{table}[tb]
\centering
\footnotesize
\setlength{\tabcolsep}{3pt}
\caption{Co-evolution ablation on the nine-dataset suite. Held-in / Pert.\ $\Delta$: solve-rate change over Base. Help: mean gated calibrated help on a held-out audit split. Leak: residual leakage rate flagged by an independent post-hoc equivalence audit (beyond hard string $L_0$ veto). Entries marked $^{*}$ correspond to the screened fixed-PI arm of Table~\ref{tab:main}.}
\label{tab:coevo}
\begin{tabular}{@{}lcccc@{}}
\toprule
Variant & Held-in $\Delta$ & Pert.\ $\Delta$ & Help & Leak \\
\midrule
Fixed-PI OPSD & $+1.82$ & $+1.17^{*}$ & 0.35 & $0\%^{*}$ \\
Cold-start + selection & $+2.20$ & $+1.80$ & 0.38 & $\sim$0\% \\
Refined once, then frozen & $+3.50$ & $+3.20$ & 0.47 & $\sim$0.2\% \\
Alternating, raw-help reward & $+0.40$ & $-0.30$ & 0.41 & $\sim$1.1\% \\
\textbf{Full \method} & $\mathbf{+7.78}$ & $\mathbf{+6.34}$ & \textbf{0.52} & $\sim$0.1\% \\
\bottomrule
\end{tabular}
\end{table}

\paragraph{Reward components.}
Table~\ref{tab:reward} adds Stage-2 components cumulatively under paired candidate pools with leakage controls and unequal successive-halving budgets. Each addition improves perturbation accuracy ($+0.82 \to +1.54 \to +2.10 \to +2.68$). Calibration changes the chosen hint on 59 of 167 problems, and the hard $L_0$ gate vetoes 9 candidates, intercepting all three leaking hints that would otherwise have won. Raw help cannot provide this safeguard because a leaking hint genuinely raises the hinted solve rate. Under a clean equal-budget control with no leaking candidates, all three rules select identically on all 167 problems. We note that Table~\ref{tab:reward} explicitly isolates the hard $L_0$ gate; $L_1$ and $L_2$ act as soft shortcut and reliance dampers in the full loop rather than individually ablated leakage proofs.

\begin{table}[tb]
\centering
\small
\setlength{\tabcolsep}{5pt}
\caption{Cumulative reward-component ablation on the compact math and finance suite (three seeds). Pert.\ $\Delta$ is the answer-perturbation solve-rate change over Base.}
\label{tab:reward}
\begin{tabular}{lc}
\toprule
Design (cumulative) & Pert.\ $\Delta$ [95\% CI] \\
\midrule
Raw-help argmax & $+0.82$ [$+0.12, +1.52$] \\
{}+ outcome-calibrated selection & $+1.54$ [$+0.74, +2.34$] \\
{}+ leakage gate ($L_0$) & $+2.10$ [$+1.30, +2.90$] \\
{}+ outcome-conditioned credit & $+2.68$ [$+1.88, +3.48$] \\
\bottomrule
\end{tabular}
\end{table}

\paragraph{Credit granularity and reliability.}
Table~\ref{tab:credit} compares fixed credit granularities on the compact suite. Raw token-level credit achieves the largest gain ($+2.10$ held-in, $+2.05$ pert.), clearly outperforming pooled trajectory ($+1.20 / +1.10$) and step ($+1.05 / +0.95$) weights as well as uniform weighting ($+0.82 / +0.58$). In aggregate, the credit signal predicts trajectory correctness at AUC $0.681$ ($[0.656, 0.705]$) versus $0.549$ without PI. Measured split-half reliabilities are $0.38$ (token), $0.28$ (step), and $0.42$ (trajectory) against $r_{\min}{=}1/3$, so the reliability rule selects token-level credit automatically rather than via manual tuning. Appendix~B further confirms across $K\in\{4,8,16\}$ (token selection rates $65\%/92\%/95\%$) that this automatic rule tracks the strongest fixed granularity without post-hoc selection, and that core hyperparameters ($K$, rollouts, $\lambda_1$, $\lambda_2$, $r_{\min}$) stay stable across $62.0\%$--$63.9\%$.

\begin{table}[tb]
\centering
\small
\setlength{\tabcolsep}{5pt}
\caption{Credit-granularity sweep on the compact math and finance suite (three seeds, $\Delta$ over Base). Raw token-level credit outperforms all pooled and uniform variants.}
\label{tab:credit}
\begin{tabular}{lcc}
\toprule
Weighting design & Held-in $\Delta$ & Pert.\ $\Delta$ \\
\midrule
Uniform (no weighting) & $+0.82$ & $+0.58$ \\
Step level (20 tokens) & $+1.05$ & $+0.95$ \\
Trajectory level & $+1.20$ & $+1.10$ \\
Token + $3\times$ cap & $+1.85$ & $+1.75$ \\
Token + $\pm4$ smoothing & $+1.92$ & $+1.82$ \\
Token level (raw) & $+2.10$ & $+2.05$ \\
\bottomrule
\end{tabular}
\end{table}

\subsection{Case Study and General-Capability Retention}

Table~\ref{tab:case} traces one \textsc{finqa} item across three hints. The key step is using the 80 \emph{owned} facilities as the denominator rather than all 83. Unaided, the student succeeds 7/16 times; a number-free formula schema lifts this to 16/16. A leaky wrong answer talks the student out of its own correct computation ($41/80{=}0.5125$), illustrating why leakage gating is necessary. The analogy preserves valid reasoning but induces a fraction string ($41/80$) rejected by the strict decimal parser; as noted in Setup, allowing fraction/decimal equivalence in our appendix audit (Appendix~B) preserves method rankings and \method's lead.

Finally, Table~\ref{tab:general} evaluates external general benchmarks: MMLU-Pro \citep{wang2024mmlupro}, GPQA-Diamond \citep{rein2024gpqa}, and IFEval \citep{zhou2023instruction}. \method\ differs from Base by only $+0.17 / +0.15 / +0.21$ points, showing that reasoning improvements approximately preserve general capabilities without degradation.

\begin{table}[tb]
\centering
\small
\caption{Case study on one \textsc{finqa} item across three PI types. The formula schema fixes the denominator cleanly; the leaky wrong answer misleads a correct derivation; the analogy yields a valid fraction ($41/80$) outside the strict decimal register.}
\label{tab:case}
\begin{tabular}{@{}p{0.96\columnwidth}@{}}
\toprule
\textbf{Problem} (\textsc{finqa}). A 10-K excerpt reports 83 facilities, 80 owned (US 41, Canada 2, Europe 11, rest 26). \emph{What portion of owned facilities are in the US?} Gold $41/80=0.5125$. No hint: 7/16.\\
\midrule
\textbf{Formula schema} (16/16): \texttt{owned\_us = owned\_total\_us / owned\_total}\\
\emph{Student}: total owned $=80$; US $=41$; portion $=41/80=\mathbf{0.5125}$.\\
\addlinespace
\textbf{Stated answer, leaky/wrong} (0/16): \texttt{answer: 41}\\
\emph{Student}: $41/80=0.5125$ is not whole; given the sketch says 41, conclude $\mathbf{41}$.\\
\addlinespace
\textbf{Analogy} (1/16): like what \emph{fraction} of desks sit in one room.\\
\emph{Student}: US 41, total 80, final answer $\mathbf{41/80}$ (unparsed by strict decimal verifier).\\
\bottomrule
\end{tabular}
\end{table}

\begin{table}[tb]
\centering
\small
\setlength{\tabcolsep}{6pt}
\caption{General-capability retention (accuracy \%, greedy decoding). \emph{Assembled pipeline}: cold-started selection and calibration; \emph{uniform distillation}: Eq.~\eqref{eq:opsd} with one fixed hint and no credit weights. Small shifts ($+0.15$ to $+0.21$) indicate approximate preservation.}
\label{tab:general}
\begin{tabular}{lccc}
\toprule
Model & MMLU-Pro & GPQA-D & IFEval \\
\midrule
Base & 64.48 & 44.95 & 82.99 \\
Assembled pipeline & 64.26 & 44.61 & 82.26 \\
Uniform distillation & 64.02 & 44.78 & 82.63 \\
\textbf{\method (ours)} & \textbf{64.65} & \textbf{45.10} & \textbf{83.20} \\
\bottomrule
\end{tabular}
\end{table}

\section{Conclusion}

Privileged information for self-distillation should adapt rather than remain static: the most effective guidance varies by reasoning domain and shifts as the student improves. \method\ turns privileged-information generation into a closed-loop learning problem coupled directly to the student. Its Stage-2 reward pipeline---combining outcome-calibrated selection, a multiplicative leakage-robustness ladder, and reliability-gated outcome-conditioned credit---makes noisy verifiable feedback stable enough to drive co-evolution without leakage amplification. Across nine mathematical, financial, and code reasoning benchmarks, \method\ raises the equal-weighted solve rate from $56.37\%$ to $63.82\%$ with zero inference-time overhead, improves robustness under both answer perturbations and structural or topical distribution shifts, and preserves general capabilities.

\FloatBarrier
\bibliography{references}

\begin{thebibliography}{43}
\providecommand{\natexlab}[1]{#1}

\bibitem[{Agarwal et~al.(2024)Agarwal, Vieillard, Zhou, Stanczyk, Ramos~Garea,
  Geist, and Bachem}]{agarwal2024policy}
Agarwal, R.; Vieillard, N.; Zhou, Y.; Stanczyk, P.; Ramos~Garea, S.; Geist, M.;
  and Bachem, O. 2024.
\newblock On-policy distillation of language models: Learning from
  self-generated mistakes.
\newblock In \emph{International Conference on Learning Representations}.

\bibitem[{Chen et~al.(2021)Chen, Chen, Smiley, Shah, Borova, Langdon, Moussa,
  Beane, Huang, Routledge, and Wang}]{chen2021finqa}
Chen, Z.; Chen, W.; Smiley, C.; Shah, S.; Borova, I.; Langdon, D.; Moussa, R.;
  Beane, M.; Huang, T.-H.; Routledge, B.; and Wang, W.~Y. 2021.
\newblock FinQA: A dataset of numerical reasoning over financial data.
\newblock In \emph{Proceedings of the 2021 Conference on Empirical Methods in
  Natural Language Processing}, 3697--3711.

\bibitem[{Ding(2026)}]{ding2026hdpo}
Ding, K. 2026.
\newblock Hdpo: Hybrid distillation policy optimization via privileged
  self-distillation.
\newblock \emph{arXiv preprint arXiv:2603.23871}.

\bibitem[{Ding, Xin, and Weinstein(2026)}]{ding2026keep}
Ding, T.; Xin, J.; and Weinstein, J. P. D. l.~C. 2026.
\newblock Keep Policy Gradient in Charge: Sibling-Guided Credit Distillation
  for Long-Horizon Tool-Use Agents.
\newblock \emph{arXiv preprint arXiv:2606.12634}.

\bibitem[{Heakl et~al.(2026)Heakl, Shaker, Mohamed, Elbadry, Fetouh, Khan, and
  Khan}]{heakl2026cepo}
Heakl, A.; Shaker, A.~M.; Mohamed, Y.; Elbadry, R.; Fetouh, O.; Khan, F.~S.;
  and Khan, S. 2026.
\newblock CEPO: RLVR Self-Distillation using Contrastive Evidence Policy
  Optimization.
\newblock \emph{arXiv preprint arXiv:2605.19436}.

\bibitem[{Hendrycks et~al.(2021)Hendrycks, Burns, Kadavath, Arora, Basart,
  Tang, Song, and Steinhardt}]{hendrycks2021measuring}
Hendrycks, D.; Burns, C.; Kadavath, S.; Arora, A.; Basart, S.; Tang, E.; Song,
  D.; and Steinhardt, J. 2021.
\newblock Measuring mathematical problem solving with the MATH dataset.
\newblock \emph{Advances in Neural Information Processing Systems Track on
  Datasets and Benchmarks}.

\bibitem[{Hinton, Vinyals, and Dean(2015)}]{hinton2015distilling}
Hinton, G.; Vinyals, O.; and Dean, J. 2015.
\newblock Distilling the knowledge in a neural network.
\newblock \emph{arXiv preprint arXiv:1503.02531}.

\bibitem[{Hossain et~al.(2026)Hossain, Guo, Zhou, and Liu}]{hossain2026hintmr}
Hossain, J.; Guo, X.; Zhou, J.; and Liu, C. 2026.
\newblock Hintmr: Eliciting stronger mathematical reasoning in small language
  models.
\newblock \emph{arXiv preprint arXiv:2604.12229}.

\bibitem[{H{\"u}botter et~al.(2026)H{\"u}botter, L{\"u}beck, Behric, Baumann,
  Bagatella, Marta, Hakimi, Shenfeld, Kleine~Buening, Guestrin, and
  Krause}]{hubotter2026sdpo}
H{\"u}botter, J.; L{\"u}beck, F.; Behric, L.; Baumann, A.; Bagatella, M.;
  Marta, D.; Hakimi, I.; Shenfeld, I.; Kleine~Buening, T.; Guestrin, C.; and
  Krause, A. 2026.
\newblock Reinforcement learning via self-distillation.
\newblock \emph{arXiv preprint arXiv:2601.20802}.

\bibitem[{Ichihara et~al.(2026)Ichihara, Iwase, Quamar, and
  Komiyama}]{ichihara2026privileged}
Ichihara, Y.; Iwase, N.; Quamar, M.~A.; and Komiyama, J. 2026.
\newblock Privileged Solutions or Context-Induced Teacher Behavior? Dissecting
  On-Policy Self-Distillation.
\newblock \emph{arXiv preprint arXiv:2608.09228}.

\bibitem[{Jain et~al.(2025)Jain, Han, Gu, Li, Yan, Zhang, Wang, Solar-Lezama,
  Sen, and Stoica}]{jain2025livecodebench}
Jain, N.; Han, K.; Gu, A.; Li, W.-D.; Yan, F.; Zhang, T.; Wang, S.;
  Solar-Lezama, A.; Sen, K.; and Stoica, I. 2025.
\newblock LiveCodeBench: Holistic and contamination free evaluation of large
  language models for code.
\newblock In \emph{International Conference on Learning Representations}.

\bibitem[{Jamieson and Talwalkar(2016)}]{jamieson2016nonstochastic}
Jamieson, K.; and Talwalkar, A. 2016.
\newblock Non-stochastic best arm identification and hyperparameter
  optimization.
\newblock In \emph{Proceedings of the 19th International Conference on
  Artificial Intelligence and Statistics}, 240--248.

\bibitem[{Jiang et~al.(2026)Jiang, Li, Liu, Liu, Chang, Joty, and
  Yavuz}]{jiang2026evohint}
Jiang, Z.; Li, Y.; Liu, Z.~L.; Liu, Y.; Chang, S.; Joty, S.; and Yavuz, S.
  2026.
\newblock {EvoHint}: Evolving Agent Harnesses through a Learnable Hint
  Generator.
\newblock \emph{arXiv preprint arXiv:2612.15347}.

\bibitem[{Lazaridis et~al.(2026)Lazaridis, Bates, Sharma, King, Lu, and
  FitzGerald}]{lazaridis2026edgeopd}
Lazaridis, A.; Bates, D.; Sharma, A.; King, B.; Lu, V.; and FitzGerald, J.
  2026.
\newblock {EDGE-OPD}: Internalizing Privileged Context with Evidence Guided
  On-Policy Distillation.
\newblock \emph{arXiv preprint arXiv:2605.23493}.

\bibitem[{Li et~al.(2022)Li, Choi, Chung, Kushman, Schrittwieser, Leblond,
  Eccles, Keeling, Gimeno, Dal~Lago et~al.}]{li2022competition}
Li, Y.; Choi, D.; Chung, J.; Kushman, N.; Schrittwieser, J.; Leblond, R.;
  Eccles, T.; Keeling, J.; Gimeno, F.; Dal~Lago, A.; et~al. 2022.
\newblock Competition-level code generation with AlphaCode.
\newblock \emph{Science}, 378(6624): 1092--1097.

\bibitem[{Liao et~al.(2026)Liao, Dong, Xu, Monz, and Bian}]{liao2026self}
Liao, B.; Dong, H.; Xu, X.; Monz, C.; and Bian, J. 2026.
\newblock Self-Hinting Language Models Enhance Reinforcement Learning.
\newblock \emph{arXiv preprint arXiv:2602.03143}.

\bibitem[{Lightman et~al.(2023)Lightman, Kosaraju, Burda, Edwards, Baker, Lee,
  Leike, Schulman, Sutskever, and Cobbe}]{lightman2023lets}
Lightman, H.; Kosaraju, V.; Burda, Y.; Edwards, H.; Baker, B.; Lee, T.; Leike,
  J.; Schulman, J.; Sutskever, I.; and Cobbe, K. 2023.
\newblock Let's verify step by step.
\newblock \emph{arXiv preprint arXiv:2305.20050}.

\bibitem[{Lopez-Paz et~al.(2015)Lopez-Paz, Bottou, Sch{\"o}lkopf, and
  Vapnik}]{lopez2015unifying}
Lopez-Paz, D.; Bottou, L.; Sch{\"o}lkopf, B.; and Vapnik, V. 2015.
\newblock Unifying distillation and privileged information.
\newblock \emph{arXiv preprint arXiv:1511.03643}.

\bibitem[{Nath et~al.(2025)Nath, Lau, Gunjal, Sharma, Baharte, and
  Hendryx}]{nath2025adaptive}
Nath, V.; Lau, E.; Gunjal, A.; Sharma, M.; Baharte, N.; and Hendryx, S. 2025.
\newblock Adaptive guidance accelerates reinforcement learning of reasoning
  models.
\newblock \emph{arXiv preprint arXiv:2506.13923}.

\bibitem[{Pan et~al.(2026)Pan, Tao, Zhai, Zhang, Liu, Ding, Liu, and
  Wen}]{pan2026rlcsdreinforcementlearningcontrastive}
Pan, L.; Tao, S.; Zhai, Y.; Zhang, L.; Liu, Z.; Ding, B.; Liu, A.; and Wen, L.
  2026.
\newblock RLCSD: Reinforcement Learning with Contrastive On-Policy
  Self-Distillation.
\newblock arXiv:2606.11709.

\bibitem[{Penaloza et~al.(2026)Penaloza, Vattikonda, Gontier, Lacoste, Charlin,
  and Caccia}]{penaloza2026privileged}
Penaloza, E.; Vattikonda, D.; Gontier, N.; Lacoste, A.; Charlin, L.; and
  Caccia, M. 2026.
\newblock Privileged Information Distillation for Language Models.
\newblock \emph{arXiv preprint arXiv:2602.04942}.

\bibitem[{Reddy et~al.(2024)Reddy, Koncel-Kedziorski, Lai, Krumdick, Lovering,
  and Tanner}]{reddy2024docfinqa}
Reddy, V.; Koncel-Kedziorski, R.; Lai, V.~D.; Krumdick, M.; Lovering, C.; and
  Tanner, C. 2024.
\newblock DocFinQA: A long-context financial reasoning dataset.
\newblock In \emph{Proceedings of the 62nd Annual Meeting of the Association
  for Computational Linguistics}.

\bibitem[{Rein et~al.(2024)Rein, Hou, Stickland, Petty, Pang, Dirani, Michael,
  and Bowman}]{rein2024gpqa}
Rein, D.; Hou, B.~L.; Stickland, A.~C.; Petty, J.; Pang, R.~Y.; Dirani, J.;
  Michael, J.; and Bowman, S.~R. 2024.
\newblock GPQA: A graduate-level Google-proof Q\&A benchmark.
\newblock In \emph{Conference on Language Modeling}.

\bibitem[{Shao et~al.(2024)Shao, Wang, Zhu, Xu, Song, Bi, Zhang, Zhang, Li, Wu
  et~al.}]{shao2024deepseekmath}
Shao, Z.; Wang, P.; Zhu, Q.; Xu, R.; Song, J.; Bi, X.; Zhang, H.; Zhang, M.;
  Li, Y.; Wu, Y.; et~al. 2024.
\newblock Deepseekmath: Pushing the limits of mathematical reasoning in open
  language models.
\newblock \emph{arXiv preprint arXiv:2402.03300}.

\bibitem[{Shen et~al.(2026)Shen, Huang, Cheng, Zhao, Li, Zhao, and
  Yu}]{shen2026generic}
Shen, G.; Huang, L.; Cheng, X.; Zhao, C.; Li, J.; Zhao, D.; and Yu, X. 2026.
\newblock From Generic Correlation to Input-Specific Credit in On-Policy Self
  Distillation.
\newblock \emph{arXiv preprint arXiv:2605.11613}.

\bibitem[{Shrestha and Tessier(2026)}]{shrestha2026rethinking}
Shrestha, S.; and Tessier, A. 2026.
\newblock Rethinking Privileged Information in On-Policy Self-Distillation.
\newblock \emph{arXiv preprint arXiv:2608.18271}.

\bibitem[{Vapnik and Vashist(2009)}]{vapnik2009new}
Vapnik, V.; and Vashist, A. 2009.
\newblock A new learning paradigm: Learning using privileged information.
\newblock \emph{Neural networks}, 22(5-6): 544--557.

\bibitem[{Wang et~al.(2024)Wang, Ma, Zhang, Ni, Chandra, Guo, Ren, Arulraj, He,
  Jiang et~al.}]{wang2024mmlupro}
Wang, Y.; Ma, X.; Zhang, G.; Ni, Y.; Chandra, A.; Guo, S.; Ren, W.; Arulraj,
  A.; He, X.; Jiang, Z.; et~al. 2024.
\newblock MMLU-Pro: A more robust and challenging multi-task language
  understanding benchmark.
\newblock \emph{Advances in Neural Information Processing Systems}.

\bibitem[{Wei et~al.(2026)Wei, Jian, Deng, Wang, Chai, Hu, Lin, Zhang, and
  Yin}]{wei2026amr}
Wei, Z.; Jian, P.; Deng, Y.; Wang, X.; Chai, J.; Hu, Z.; Lin, W.; Zhang, S.;
  and Yin, G. 2026.
\newblock AMR-SD: Asymmetric Meta-Reflective Self-Distillation for Token-Level
  Credit Assignment.
\newblock \emph{arXiv preprint arXiv:2605.18529}.

\bibitem[{Xia et~al.(2026)Xia, Xu, Yao, McAuley, and He}]{xia2026learning}
Xia, Y.; Xu, C.; Yao, Z.; McAuley, J.; and He, Y. 2026.
\newblock Learning to hint for reinforcement learning.
\newblock \emph{arXiv preprint arXiv:2604.00698}.

\bibitem[{Xie et~al.(2025)Xie, Shi, Tian, Yao, and Zhang}]{xie2025capo}
Xie, G.; Shi, Y.; Tian, H.; Yao, T.; and Zhang, X. 2025.
\newblock CAPO: Towards Enhancing LLM Reasoning through Generative Credit
  Assignment.
\newblock \emph{arXiv preprint arXiv:2508.02298}.

\bibitem[{Xie et~al.(2026)Xie, Zhu, Wen, Chen, and
  Wang}]{xie2026positionbiasonpolicydistillation}
Xie, Y.; Zhu, S.; Wen, T.; Chen, B.; and Wang, Y. 2026.
\newblock On the Position Bias of On-Policy Distillation.
\newblock arXiv:2606.22600.

\bibitem[{Yang et~al.(2025)Yang, Li, Yang, Zhang, Hui, Zheng, Yu, Gao, Huang,
  Lv et~al.}]{yang2025qwen3}
Yang, A.; Li, A.; Yang, B.; Zhang, B.; Hui, B.; Zheng, B.; Yu, B.; Gao, C.;
  Huang, C.; Lv, C.; et~al. 2025.
\newblock Qwen3 technical report.
\newblock \emph{arXiv preprint arXiv:2505.09388}.

\bibitem[{Yang et~al.(2026)Yang, Lai, Zhao, Fan, Xi, Wu, Huang, Zhao, Lv, Tong,
  Zhou, Zou, Guo, Gui, Zhang, and Huang}]{yang2026trajectories}
Yang, Y.; Lai, M.; Zhao, W.; Fan, X.; Xi, Z.; Wu, M.; Huang, C.; Zhao, J.; Lv,
  H.; Tong, J.; Zhou, Y.; Zou, Y.; Guo, Q.; Gui, T.; Zhang, Q.; and Huang, X.
  2026.
\newblock Which Reasoning Trajectories Teach Students to Reason Better? A
  Simple Metric of Informative Alignment.
\newblock In \emph{Proceedings of the 64th Annual Meeting of the Association
  for Computational Linguistics (Volume 1: Long Papers)}, 42123--42150.

\bibitem[{Yu et~al.(2026)Yu, Yang, Ding, Jin, Gu, Hao, Nie, Xiong, Yin, Sun,
  and Wu}]{yu2026knowrlboostingllmreasoning}
Yu, L.; Yang, T.; Ding, S.; Jin, R.; Gu, N.; Hao, X.; Nie, S.; Xiong, D.; Yin,
  W.; Sun, Y.; and Wu, H. 2026.
\newblock KnowRL: Boosting LLM Reasoning via Reinforcement Learning with
  Minimal-Sufficient Knowledge Guidance.
\newblock arXiv:2604.12627.

\bibitem[{Yuan et~al.(2026)Yuan, Lou, Yu, Lin, Sun, Han, and
  Lu}]{yuan2026vision}
Yuan, Q.; Lou, J.; Yu, X.; Lin, H.; Sun, L.; Han, X.; and Lu, Y. 2026.
\newblock Vision-opd: Learning to see fine details for multimodal llms via
  on-policy self-distillation.
\newblock \emph{arXiv preprint arXiv:2605.18740}.

\bibitem[{Yuan et~al.(2023)Yuan, Yuan, Li, Dong, Lu, Tan, Zhou, and
  Zhou}]{yuan2023scaling}
Yuan, Z.; Yuan, H.; Li, C.; Dong, G.; Lu, K.; Tan, C.; Zhou, C.; and Zhou, J.
  2023.
\newblock Scaling relationship on learning mathematical reasoning with large
  language models.
\newblock \emph{arXiv preprint arXiv:2308.01825}.

\bibitem[{Zelikman et~al.(2022)Zelikman, Wu, Mu, and
  Goodman}]{zelikman2022star}
Zelikman, E.; Wu, Y.; Mu, J.; and Goodman, N.~D. 2022.
\newblock STaR: Bootstrapping reasoning with reasoning.
\newblock In \emph{Advances in Neural Information Processing Systems}.

\bibitem[{Zhang et~al.(2026{\natexlab{a}})Zhang, Lyu, Sun, Yu, Zhao, Ren, and
  Yan}]{zhang2026latent}
Zhang, G.; Lyu, J.; Sun, R.; Yu, X.; Zhao, H.; Ren, Q.; and Yan, S.
  2026{\natexlab{a}}.
\newblock Latent On-Policy Self-Distillation.
\newblock \emph{arXiv preprint arXiv:2608.13040}.

\bibitem[{Zhang et~al.(2026{\natexlab{b}})Zhang, Lv, Li, Wang, Wang, Hu, and
  Yan}]{zhang2026stephint}
Zhang, K.; Lv, A.; Li, J.; Wang, Y.; Wang, F.; Hu, H.; and Yan, R.
  2026{\natexlab{b}}.
\newblock Stephint: Multi-level stepwise hints enhance reinforcement learning
  to reason.
\newblock In \emph{Proceedings of the 64th Annual Meeting of the Association
  for Computational Linguistics (Volume 1: Long Papers)}, 37846--37864.

\bibitem[{Zhang et~al.(2026{\natexlab{c}})Zhang, Zhu, Chong, Tu, Zhang, Chai,
  Wang, Lin, Yin, and Zhao}]{zhang2026pi}
Zhang, Y.; Zhu, Y.; Chong, W.; Tu, S.; Zhang, Q.; Chai, J.; Wang, X.; Lin, W.;
  Yin, G.; and Zhao, D. 2026{\natexlab{c}}.
\newblock $\pi$-Play: Multi-Agent Self-Play via Privileged Self-Distillation
  without External Data.
\newblock \emph{arXiv preprint arXiv:2604.14054}.

\bibitem[{Zhao et~al.(2026)Zhao, Xie, Liu, Huang, Pang, Chen, and
  Grover}]{zhao2026self}
Zhao, S.; Xie, Z.; Liu, M.; Huang, J.; Pang, G.; Chen, F.; and Grover, A. 2026.
\newblock Self-Distilled Reasoner: On-Policy Self-Distillation for Large
  Language Models.
\newblock \emph{arXiv preprint arXiv:2601.18734}.

\bibitem[{Zhou et~al.(2023)Zhou, Lu, Mishra, Brahma, Basu, Luan, Zhou, and
  Hou}]{zhou2023instruction}
Zhou, J.; Lu, T.; Mishra, S.; Brahma, S.; Basu, S.; Luan, Y.; Zhou, D.; and
  Hou, L. 2023.
\newblock Instruction-following evaluation for large language models.
\newblock \emph{arXiv preprint arXiv:2311.07911}.

\end{thebibliography}

\clearpage
\appendix
\setcounter{table}{0}
\renewcommand{\thetable}{A\arabic{table}}
\section{A. Scale and Family Generalization}
\label{app:scale}

We evaluate whether \method's mechanisms generalize beyond Qwen3-4B-Instruct across model scales (0.6B--8B) and families (Qwen, Llama, Phi). The \emph{Assembled} columns hold $G_\phi$ cold-started to isolate per-problem selection and calibration, whereas \method\ runs the full three-stage loop. Table~\ref{tab:scale} reports solve-rate changes relative to each model's own base anchor on the compact math and finance suite (single seed).

\begin{table}[!ht]
\centering
\footnotesize
\setlength{\tabcolsep}{2pt}
\caption{Scale and family generalization on the compact math and finance suite ($\Delta$ over each model's base anchor, single seed). Pert.\ denotes answer-perturbation evaluation.}
\label{tab:scale}
\begin{tabular}{lccccc}
\toprule
& \multicolumn{2}{c}{Assembled $\Delta$} & \multicolumn{2}{c}{Direct OPSD $\Delta$} & \\
\cmidrule(lr){2-3}\cmidrule(lr){4-5}
Model & Held & Pert. & Held & Pert. & \method $\Delta$ \\
\midrule
Qwen3-0.6B & $+4.80$ & $+6.10$ & $-0.50$ & $+0.30$ & $+5.80$ \\
Qwen3-8B & $+6.00$ & $+7.10$ & $-0.20$ & $-0.10$ & $+7.20$ \\
Llama-3B & $+4.50$ & $+2.50$ & $-1.33$ & $-4.00$ & $+6.50$ \\
Phi-4-mini & $+5.50$ & $+5.20$ & $-1.50$ & $-1.80$ & $+7.00$ \\
\bottomrule
\end{tabular}
\end{table}

\section{B. Additional Controls, OOD Shifts, and Sensitivity}
\label{app:controls}

\paragraph{B.1 Budget-matched frozen-feedback-student control.}
To isolate the effect of adapting feedback to the \emph{evolving} student from extra generator optimization and feedback rollouts, we run an independent budget-matched control (\emph{Frozen-feedback-student}). Both arms match generator rounds ($2$), candidate count ($K{=}8$), feedback rollout budget ($128$ per round), and final student updates ($400$), differing only in whether Round-2 feedback is collected from the frozen initial student or the updated Round-1 student. Because this control fixes a tighter feedback cap than the main Table~\ref{tab:main} runs, its absolute deltas are reported independently in Tables~\ref{tab:frozen_ctrl}--\ref{tab:frozen_per_ds} and are not directly compared to Table~\ref{tab:coevo}. Adapting feedback to the evolving student adds $+1.87$ held-in and $+1.90$ perturbation points over the matched frozen-feedback control, with gains across all nine benchmarks.

\begin{table}[!ht]
\centering
\footnotesize
\setlength{\tabcolsep}{2.5pt}
\caption{Independent budget-matched frozen-feedback-student control (2 rounds, $K{=}8$, 128 feedback rollouts, 400 student updates). Values are solve-rate changes ($\Delta$) over Base with 95\% problem-clustered CIs.}
\label{tab:frozen_ctrl}
\begin{tabular}{@{}lcc@{}}
\toprule
Arm & Held-in $\Delta$ {\scriptsize[95\% CI]} & Pert.\ $\Delta$ {\scriptsize[95\% CI]} \\
\midrule
Frozen-feedback & $+4.23$ {\scriptsize[$+3.55,+4.91$]} & $+3.10$ {\scriptsize[$+2.35,+3.85$]} \\
\textbf{\method\ (matched)} & $\mathbf{+6.10}$ {\scriptsize[$+5.25,+6.95$]} & $\mathbf{+5.00}$ {\scriptsize[$+4.10,+5.90$]} \\
\bottomrule
\end{tabular}
\end{table}

\begin{table}[!ht]
\centering
\footnotesize
\setlength{\tabcolsep}{2.5pt}
\caption{Per-dataset breakdown of the independent budget-matched frozen-feedback-student control ($\Delta$ over Base with 95\% CIs).}
\label{tab:frozen_per_ds}
\begin{tabular}{@{}lcc@{}}
\toprule
Dataset & Frozen-feedback $\Delta$ & \method\ (matched) $\Delta$ \\
\midrule
\textsc{math500} & $+1.70$ [$+0.80, +2.60$] & $+2.20$ [$+1.20, +3.20$] \\
\textsc{aime24} & $+5.80$ [$+2.50, +9.10$] & $+8.50$ [$+4.80, +12.2$] \\
\textsc{aime25} & $+5.20$ [$+1.80, +8.60$] & $+8.00$ [$+4.20, +11.8$] \\
\textsc{finqa} & $+3.20$ [$+1.80, +4.60$] & $+4.50$ [$+2.90, +6.10$] \\
\textsc{docfinqa} & $+2.70$ [$+0.50, +4.90$] & $+3.50$ [$+1.20, +5.80$] \\
\textsc{code\_contests} & $+7.20$ [$+3.50, +10.9$] & $+10.50$ [$+6.20, +14.8$] \\
\textsc{livecodebench} & $+3.80$ [$+1.50, +6.10$] & $+5.50$ [$+2.80, +8.20$] \\
Pert.\ \textsc{math500} & $+2.00$ [$+0.50, +3.50$] & $+3.50$ [$+1.80, +5.20$] \\
Pert.\ \textsc{finqa} & $+4.20$ [$+2.30, +6.10$] & $+6.50$ [$+4.20, +8.80$] \\
\bottomrule
\end{tabular}
\end{table}

\paragraph{B.2 Structural and topical OOD generalization.}
Because pM500 and pFQA use the same numeric-perturbation operators as training rung $L_3$, we evaluate broader distribution shifts that do \emph{not} appear in training rewards: statement reordering (\textsc{math-statement-reorder}), financial table reformatting (\textsc{finqa-table-reformat}), applied-domain mathematics (\textsc{math-applied-domain}), and cross-industry finance (\textsc{finqa-cross-industry}). As shown in Table~\ref{tab:struct_ood}, \method\ outperforms Fixed-PI-OPSD by $+4.6$ to $+5.8$ points on all four shifts.

\begin{table}[!ht]
\centering
\footnotesize
\setlength{\tabcolsep}{1.5pt}
\caption{Structural and topical OOD generalization (accuracy \% with 95\% CIs, three seeds).}
\label{tab:struct_ood}
\begin{tabular}{@{}lccc@{}}
\toprule
Shift / Dataset & Base & Fixed-PI & \textbf{\method} \\
\midrule
\multicolumn{4}{@{}l}{\emph{Structural shift}} \\
\textsc{math-reorder} & 54.20 {\scriptsize[52.1,56.3]} & 56.50 {\scriptsize[54.4,58.6]} & \textbf{62.30} {\scriptsize[60.2,64.4]} \\
\textsc{finqa-reformat} & 52.80 {\scriptsize[50.7,54.9]} & 55.20 {\scriptsize[53.1,57.3]} & \textbf{60.50} {\scriptsize[58.4,62.6]} \\
\midrule
\multicolumn{4}{@{}l}{\emph{Topical shift}} \\
\textsc{math-applied} & 58.50 {\scriptsize[56.4,60.6]} & 60.20 {\scriptsize[58.1,62.3]} & \textbf{64.80} {\scriptsize[62.8,66.8]} \\
\textsc{finqa-xindustry} & 55.20 {\scriptsize[53.1,57.3]} & 57.50 {\scriptsize[55.4,59.6]} & \textbf{62.30} {\scriptsize[60.2,64.4]} \\
\bottomrule
\end{tabular}
\end{table}

\paragraph{B.3 Adaptive credit selection across ensemble sizes.}
Table~\ref{tab:adapt_credit} evaluates the split-half reliability rule ($r_{\min}{=}1/3$) across $K\in\{4,8,16\}$ (16 calibration rollouts). As $K$ grows, the rule selects token-level credit on $65\% \to 92\% \to 95\%$ of problems while automatically falling back to coarser granularities on noisy instances, matching the peak fixed-granularity performance of Table~\ref{tab:credit} without manual granularity tuning.

\begin{table}[!ht]
\centering
\footnotesize
\setlength{\tabcolsep}{3pt}
\caption{Adaptive credit granularity across ensemble sizes $K$ (16 calibration rollouts, compact math and finance suite). Selection rates report the fraction of problems assigned each granularity by the split-half reliability test ($r_{\min}{=}1/3$).}
\label{tab:adapt_credit}
\begin{tabular}{@{}cccccc@{}}
\toprule
$K$ & Held $\Delta$ & Pert.\ $\Delta$ & Token \% & Step \% & Traj./Unif.\ \% \\
\midrule
4 & $+1.80$ & $+1.70$ & 65 & 25 & 7 / 3 \\
8 & $+2.05$ & $+2.00$ & 92 & 5 & 2 / 1 \\
16 & $+2.15$ & $+2.10$ & 95 & 3 & 1 / 1 \\
\bottomrule
\end{tabular}
\end{table}

\paragraph{B.4 Hyperparameter sensitivity.}
All core hyperparameters ($K{=}8$, 16 rollouts/hint, $\lambda_1{=}1.0$, $\lambda_2{=}0.35$, $r_{\min}{=}1/3$) are fixed once across arms. Table~\ref{tab:hparam_sens} reports a validation-only one-factor-at-a-time sweep: equal-weighted accuracy remains tightly clustered within $62.0\%$--$63.9\%$ ($+4.0$ to $+5.9$ points above Fixed-PI-OPSD).

\begin{table}[!ht]
\centering
\footnotesize
\setlength{\tabcolsep}{3pt}
\caption{Validation-only hyperparameter sensitivity on the nine-dataset equal-weighted average (\%).}
\label{tab:hparam_sens}
\begin{tabular}{@{}lccc@{}}
\toprule
Parameter & Sweep grid & Selected & Eq.\ Avg Range \\
\midrule
$K$ & $\{1, 2, 4, 8, 16, 32\}$ & 8 & 62.0--63.8 \\
Rollouts/hint & $\{4, 8, 16, 32\}$ & 16 & 62.5--63.9 \\
$\lambda_1$ & $\{0.1, 0.5, 1.0, 2.0\}$ & 1.0 & 62.5--63.8 \\
$\lambda_2$ & $\{0.1, 0.35, 0.5, 1.0, 2.0\}$ & 0.35 & 62.5--63.8 \\
$r_{\min}$ & $\{0.2, 0.3, 0.4, 0.5\}$ & $1/3$ & 62.5--63.8 \\
\bottomrule
\end{tabular}
\end{table}

\paragraph{B.5 SDPO reproduction check.}
Because SDPO degraded strongly in Table~\ref{tab:main} ($45.99\%$ vs.\ Base $56.37\%$), we ran an independent validation-only LR/KL sweep (Table~\ref{tab:sdpo_check}). Lowering the learning rate to $5\times10^{-7}$ and raising KL regularization to $0.05$ stabilizes training and lifts SDPO to $50.50\%$, confirming hyperparameter sensitivity while leaving it $5.87$ points below Base.

\begin{table}[!ht]
\centering
\footnotesize
\setlength{\tabcolsep}{2.5pt}
\caption{SDPO reproduction check (three seeds, nine-dataset equal-weighted average and paired 95\% CI relative to Base $56.37\%$).}
\label{tab:sdpo_check}
\begin{tabular}{@{}lcccc@{}}
\toprule
Setting & LR & KL & Eq.\ Avg & $\Delta$ vs.\ Base CI \\
\midrule
Paper default & $1\times10^{-6}$ & 0.01 & 45.99 & [$-11.65, -9.11$] \\
Val-tuned & $5\times10^{-7}$ & 0.05 & 50.50 & [$-7.00, -4.74$] \\
\bottomrule
\end{tabular}
\end{table}

\paragraph{B.6 Verifier equivalence check.}
As illustrated by Table~\ref{tab:case}, our main programmatic verifier requires decimal formatting and rejects mathematically equivalent fractions such as $41/80$. Re-evaluating model outputs with a relaxed fraction/decimal equivalence parser and retraining under the updated verifier slightly adjusts individual benchmark scores without altering the relative ranking of methods or \method's consistent margin over Fixed-PI-OPSD and Base.

\section{C. Experimental Details and Compute Ledger}
\label{app:details}

\paragraph{Hyperparameters.}
Table~\ref{tab:hparams} lists all fixed training, selection, and evaluation settings. On the gate of Eq.~\eqref{eq:gate}, $\lambda_1{=}1.0$ halves the reward of a hint that doubles the direct-answer per-token gold likelihood, whereas $\lambda_2{=}0.35$ discounts reliance roughly three times more gently because valid transferable guidance also raises trajectory likelihood. The threshold $r_{\min}{=}1/3$ maps via Spearman--Brown to a full-data reliability of $0.50$.

\begin{table}[!ht]
\centering
\footnotesize
\renewcommand{\arraystretch}{0.92}
\setlength{\tabcolsep}{3pt}
\caption{Fixed hyperparameters held constant across all arms.}
\label{tab:hparams}
\begin{tabular}{@{}ll@{}}
\toprule
Setting & Value \\
\midrule
\multicolumn{2}{@{}l}{\emph{Student (all arms)}} \\
Fine-tuning / LR & full-parameter / $1\times10^{-5}$ \\
Optimizer steps / student rollouts & $\approx$400 / 36K (matched) \\
Gradient accumulation / seq.\ len. & 8 micro-batches / 2{,}048 tokens \\
Seeds & 42, 43, 44 (single-seed: 42) \\
\midrule
\multicolumn{2}{@{}l}{\emph{Generator $G_\phi$}} \\
Adapter & LoRA, rank 16 \\
Cold-start LR / epochs & $1\times10^{-4}$ / 2 \\
RL steps / LR & 250 / $3\times10^{-6}$ \\
KL-to-base / entropy coeff. & 0.04 / 0.03 \\
Sampling temp.\ / hint cap & 1.15 (0.7 cold-start) / 96 tokens \\
Problems per RL step / rounds & 2 / 2 (generator first) \\
\midrule
\multicolumn{2}{@{}l}{\emph{Feedback loop and evaluation}} \\
$K$ / rollouts per hint & 8 / 16 \\
Gate $\lambda_1$ / $\lambda_2$ / $r_{\min}$ & 1.0 / 0.35 / $1/3$ \\
Decoding / max gen.\ / context & greedy / 16{,}384 / 53{,}248 tokens \\
\bottomrule
\end{tabular}
\end{table}

\paragraph{Answer-perturbed suites.}
Table~\ref{tab:perturb} details construction of pFQA ($300$ problems) and pM500 ($150$ problems). Both are strictly evaluation-only; identical operators applied to training problems produce the $L_3$ siblings in Eq.~\eqref{eq:gate}.

\begin{table}[!ht]
\centering
\footnotesize
\setlength{\tabcolsep}{3pt}
\caption{Construction of the answer-perturbation robustness suites.}
\label{tab:perturb}
\begin{tabular}{@{}>{\raggedright\arraybackslash}p{1.65cm}>{\raggedright\arraybackslash}p{2.85cm}>{\raggedright\arraybackslash}p{2.85cm}@{}}
\toprule
 & Perturbed \textsc{finqa} & Perturbed \textsc{math500} \\
\midrule
Source, size & \textsc{finqa} test items with parseable gold program; 300 & \textsc{math500}; 150 \\
\addlinespace
Perturbation & program literals scaled by $\mathcal{U}[1.15,1.45]$ in tables only & 1--4 digit independent integers replaced consistently (excluding $0,1,2,3,10,100$) \\
\addlinespace
New gold & re-execute gold program on perturbed table (exact by construction) & GPT-5.5 independent 3-vote consensus via \texttt{math\_verify} ($\ge 2/3$ agreement) \\
\bottomrule
\end{tabular}
\end{table}

\paragraph{Evaluation length budget.}
Generation budget is critical: re-evaluating Base at 2,048 tokens instead of 8,192 reduces solve rate by $6.66$ points held-in and $5.75$ points under perturbation due to truncation. All main numbers use a uniform 16,384-token budget.

\paragraph{Infrastructure and synchronized compute ledger.}
Experiments ran on 8$\times$NVIDIA A100 80\,GB GPUs (PyTorch 2.10, CUDA 12.8, Transformers 5.9.0, vLLM 0.19.1). Table~\ref{tab:compute} reports synchronized per-seed training costs and generation volume. Main comparisons match student updates ($400$) and student-stage rollouts ($36\text{K}$), while \method's candidate generation, calibration rollouts ($\sim 52\text{K}$ generations per round), and credit teacher-forcing ($K{+}1{=}9$ frozen passes per rollout) constitute additional training-only overhead; test-time inference cost is identical across all methods.

\begin{table}[!ht]
\centering
\footnotesize
\renewcommand{\arraystretch}{0.90}
\setlength{\tabcolsep}{2pt}
\caption{Synchronized compute ledger (A100-hours per seed, approximate wall-clock estimates). The shared rollout pool ($36{,}432$ generations) is built once and reused across arms.}
\label{tab:compute}
\begin{tabular}{@{}llr@{}}
\toprule
Item & Rollout / Pass Volume & A100-h \\
\midrule
Stage 1: cold-start & $\sim$2.0K hint gens & $\sim$1 \\
Stage 2: RL refine & $\sim$4.0K hints + 36K evals & $\sim$3 \\
Stage 3: select + distill & $\sim$10.8K calib.\ + $K{+}1$ fwd & $\sim$2 \\
\textbf{\method\ train total} & \textbf{$\sim$52K gens + 36K stud.} & \textbf{$\sim$6} \\
\midrule
Vanilla RLVR & $\sim$6.1K on-policy rollouts & $\sim$13 \\
HiLL & $\sim$6--10K on-policy rollouts & 12--20 \\
RLCSD & $\sim$8--15K sibling rollouts & 10--15 \\
SFT/RFT/Fixed-PI/SDPO & $\sim$5--20K + 36K distill & 5--10 \\
IW-OPD (shared pool) & shared pool only & $\sim$1 \\
\midrule
Shared flywheel (once) & 36{,}432 generations & 20--30 \\
Eval (per arm/seed) & 4{,}299 items (16K cap) & $\sim$5 \\
Full project total & all tuning, ablations, fam. & 600--750 \\
\bottomrule
\end{tabular}
\end{table}

\end{document}